%% file: arxiv.tex
\PassOptionsToPackage{dvipsnames}{xcolor}
\PassOptionsToPackage{capitalize}{cleveref}
\PassOptionsToPackage{hyphens}{url}
\documentclass[10pt,letterpaper]{phai} %

\usepackage{lmodern}
\usepackage{adjustbox}
\let\arxivtabular\tabular \let\endarxivtabular\endtabular
\renewenvironment{tabular}{\begin{adjustbox}{max width=\linewidth}\arxivtabular}{\endarxivtabular\end{adjustbox}}
\renewenvironment{tabular*}[1]{\begin{adjustbox}{max width=#1}\arxivtabular}{\endarxivtabular\end{adjustbox}}
\AtBeginEnvironment{figure}{\let\arxivincludegraphics\includegraphics
  \renewcommand{\includegraphics}[2][]{{\linewidth=0.6\linewidth \arxivincludegraphics[#1]{#2}}}}
\usepackage{amsmath}
\usepackage{amssymb}
\usepackage[shortlabels,inline]{enumitem}
\setcitestyle{numbers,square,sort&compress}

\makeatletter
\DeclareRobustCommand\onedot{\futurelet\@let@token\@onedot}
\def\@onedot{\ifx\@let@token.\else.\null\fi\xspace}

\def\cf{\emph{cf}\onedot}

\makeatother

\input{preamble}

\newcommand{\nextview}{\textsf{ViewNeXt}\xspace}

\title{Diffusion-Based View Synthesis Revisited}
\author[1,*]{Jian~Zhang}
\author[2,3,*]{Bangya~Liu}
\author[1]{Nuo~Chen}
\author[1,4]{Hao~Wang}
\author[5]{Sisong~Bei}
\author[6]{Xinyu~Gong}
\author[7]{\newline Gordon~Wetzstein} %
\author[2]{Yipeng~Wang}
\author[1,\dagger]{Zhiwen~Fan}
\affiliation[1]{Texas A\&M University}
\affiliation[2]{2077AI}
\affiliation[3]{University of Wisconsin--Madison}
\affiliation[4]{Google DeepMind}
\affiliation[5]{Amazon}
\affiliation[6]{Adobe}
\affiliation[7]{Stanford University}
\contribution[*]{Equal contribution}
\contribution[\dagger]{Corresponding author}
\date{December 3, 2026}
\correspondence{Zhiwen Fan, \email{zhiwenfan@tamu.edu}}
\metadata[Project Page]{\url{https://phai-lab.github.io/ViewNext/}}

\RenewDocumentEnvironment{abstract}{+b}{\gdef\abstractlist{{\color{phaifg}#1}}}{}

\renewenvironment{strip}{\begin{figure*}[t]\renewcommand{\vspace}[1]{}\captionsetup{aboveskip=10pt}}{\end{figure*}}

\begin{document}
\setbox0\vbox{\input{sec/0_abstract}}
\maketitle
\suppressfloats[t] %
\input{fig/teaser}
\input{sec/1_intro}

\input{sec/2_related}

\input{sec/3_method}

\input{sec/4_experiments}

\input{sec/5_conclusion}

\input{sec/6_acknowledgments}

{
    \small
    \bibliographystyle{ieeenat_fullname}
    \bibliography{references}
}

\end{document}

%% file: preamble.tex
\usepackage[T1]{fontenc}

\usepackage{cuted} %

\usepackage{currfile} %

\usepackage{caption} %

\usepackage{multirow}
\usepackage{colortbl}
\definecolor{rankfirst}{HTML}{F09A45}
\definecolor{ranksecond}{HTML}{F6C28F}
\definecolor{rankthird}{HTML}{FBE8D4}
\newcommand{\fst}[1]{\cellcolor{rankfirst}#1}
\newcommand{\snd}[1]{\cellcolor{ranksecond}#1}
\newcommand{\trd}[1]{\cellcolor{rankthird}#1}

\ifdefined\pdfsuppressptexinfo \pdfsuppressptexinfo=-1 \fi

\usepackage{microtype}

\usepackage{xspace}
\newcommand{\paper}{Ours\xspace}

%% file: sec/0_abstract.tex
\begin{abstract}
Pretrained video diffusion models offer strong priors for novel view synthesis (NVS), yet existing adaptations either depend on explicit 3D geometry or apply invasive conditioning that alters the backbone’s native representations. In this work, we revisit how video diffusion models are adapted for NVS, guided by one principle: \textbf{preserve what the frozen backbone already does well and train only what it lacks}. Probing a frozen video model, we find that it can already transfer content from a reference view to a target view; what it lacks is precise camera control. We further analyze camera control fidelity across existing conditioning paradigms and introduce an architecture that accurately routes conditioning signals to their target frames. This design lets a single model handle both sparse-view and continuous-trajectory NVS, closing a longstanding divide between the two. Combining this architecture with carefully designed training and data recipes, our model, \nextview, achieves the best perceptual quality across a wide range of benchmarks and more accurate camera control than geometry-conditioned methods. Remarkably, the entire training curriculum takes only 650 GPU hours, further substantiating our principle. The model will be released on our project page: \url{https://phai-lab.github.io/ViewNext/}.
\end{abstract}

%% file: fig/teaser.tex
\begingroup
\setlength{\stripsep}{6pt}
\begin{strip}
\centering
\vspace{-1.5cm}
\includegraphics[width=1.0\linewidth]{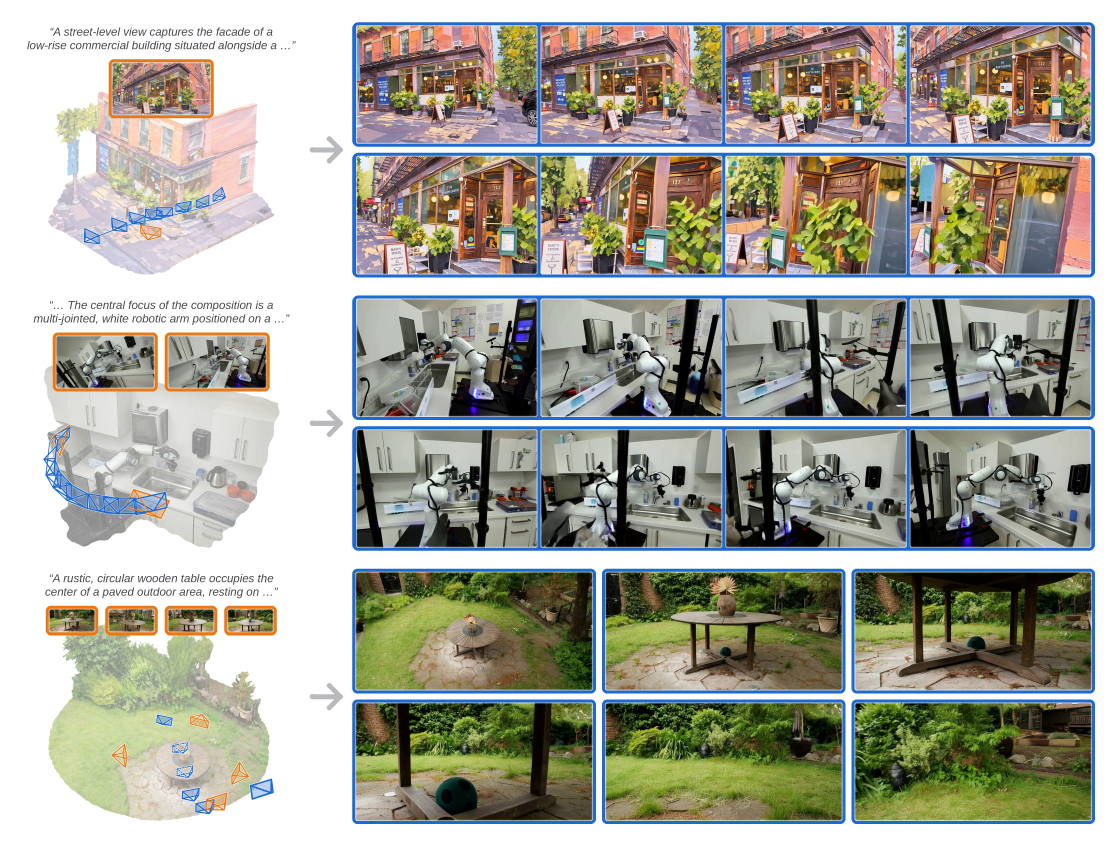}
\vspace{-1cm}
\captionof{figure}{\textbf{\nextview turns one or a few views into videos along controllable camera trajectories.} It turns one stylized street image (top) into a storefront walk, two robot-kitchen photos (middle) into an arc around the counter, and four garden photos (bottom) into a tour of free viewpoints, some under the table. Rows show sampled frames, with inputs in orange and outputs in blue. Quotes: input captions.}
\label{fig:teaser}
\end{strip}
\endgroup

%% file: sec/1_intro.tex
\section{Introduction}
\label{sec:intro}

Novel view synthesis (NVS) from limited observations requires generating content the inputs never observe, while keeping it consistent with the scene and faithful to the requested cameras.
Pretrained video models~\cite{blattmann2023svd,yang2024cogvideox,kong2024hunyuanvideo,wan2025wan,hacohen2024ltxvideo} are a promising source of such content: trained on large-scale videos, they acquire rich visual and spatiotemporal priors and generate coherent content from text or reference images.
This motivates adapting video models to camera-conditioned generation of discrete novel views and continuous trajectories from one or a few reference images (\cref{fig:teaser}).

Existing approaches have explored different strategies for adapting pretrained video diffusion models to NVS.
One line of work leverages the model's generative prior while delegating geometry to external reconstruction~\cite{you2025nvssolver,yu2024viewcrafter,ren2025gen3c,yu2025trajectorycrafter}, so its results are bounded by the accuracy and coverage of the estimated geometry.
Another line adds learned camera conditioning to the model~\cite{voleti2024sv3d,he2024cameractrl,bai2025recammaster}, relying on task-specific multi-view supervision for geometric understanding, and often reshapes its native video representation to suit NVS~\cite{wu2026framecrafter,chen2026vggtdiff}.
Either way, the model's own geometric capabilities are set aside or only partly exploited.
This raises the question we take as our starting point: which capabilities of a pretrained video model can directly serve NVS and should be preserved, and which must be added through adaptation?

To answer this question, we first probe a frozen pretrained video model, MiniMax-H3~\cite{minimax2026h3}, before any NVS training.
We find that it already supports reference-conditioned restoration: when each view occupies its own native, temporally uncompressed single-frame position, the frozen backbone draws on reference images to restore noisy target views while retaining their viewpoints.
This ability disappears when views share one position or are packed into compressed positions.
What the model lacks is a reliable viewpoint at high noise levels, where the noisy target no longer indicates where the camera should be.
We therefore preserve the native single-frame layout and add explicit camera conditioning, concentrating training on the high-noise regime where it is needed.
Under matched training, these choices keep cameras accurate far from the inputs, where the alternatives degrade.

For continuous trajectories, we likewise keep the model's native temporally compressed representation, in which it generates continuous motion.
Preserving it, however, reveals a second missing capability: each compressed position spans several frames with distinct cameras, and under straightforward per-frame conditioning the model responds weakly to one frame's camera change and spreads it to neighbors.
As the autoencoder preserves such changes, what is missing is associating each camera with its own output frame.
We trace this to two obstacles: cameras within a compressed position carry no frame-specific address, and smooth training trajectories let the model infer intermediate viewpoints from neighboring frames instead of reading their cameras.
We address them with \emph{camera registers}, auxiliary tokens that carry each frame's camera at its own temporal address, and with joint frame-pose perturbations that make each frame's camera informative.
Together, they let each frame follow its own camera without disturbing its neighbors, which in turn also improves trajectory consistency.

We introduce \nextview, one shared-weight model for both tasks, since both preserved representations are native to the same backbone: sparse target views occupy their own single-frame positions, and dense trajectories use the compressed representation.
The two also compose: sparse views generated first anchor the trajectory between them~\cite{zhou2025stable}.
Across sparse-view and trajectory benchmarks, \nextview outperforms state-of-the-art methods in perceptual quality and temporal stability, with a training curriculum of only 650 GPU hrs. Check our supplementary for generated video.

Our contributions are threefold:
\begin{itemize}
    \item \textbf{Native capabilities:} We show that a frozen video model, in its native layout, already restores target views from references and needs explicit cameras mainly at high noise.
    \item \textbf{Per-frame control:} Within compressed latents, camera registers and joint frame-pose perturbations let each frame follow its own camera rather than its neighbors'.
    \item \textbf{Unified model:} One shared-weight model performs both sparse-view synthesis and trajectory generation, matching or exceeding single-task models at matched data.
\end{itemize}

%% file: sec/2_related.tex
\section{Related Work}
\label{sec:related}

\paragraph{Generalizable novel view synthesis.}
Regression-based models predict novel views or 3D Gaussians in one forward pass~\cite{charatan2023pixelsplat,chen2024mvsplat,jin2024lvsm,jiang2025rayzer,szymanowicz2026lagernvs,xu2024depthsplat,ye2026yonosplat,lin2025depth} but give a single estimate of content hidden from the inputs.
Generative methods synthesize plausible content there from image and multi-view diffusion priors~\cite{liu2023zero123,sargent2023zeronvs,wu2024reconfusion,gao2024cat3d,szymanowicz2025bolt3d,zhou2025stable}, and Kaleido learns view synthesis from video as a subdomain of video generation~\cite{liu2026kaleido}.
Stable Virtual Camera (SEVA)~\cite{zhou2025stable} serves sparse views and trajectories with one model that represents each view without temporal compression.
Geometry-conditioned methods such as UniWorld-View render estimated scene geometry at the target cameras and let a video or multi-view diffusion model complete the renderings~\cite{you2025nvssolver,yu2024viewcrafter,ma2025see3d,ren2025gen3c,yu2025trajectorycrafter,huang2025voyager,zhou2026uniworldview}, so reconstruction errors can propagate into the generated views.
Camera-conditioned methods use video priors for object orbits~\cite{voleti2024sv3d,chen2024v3d,liang2026orbitnvs} or scene trajectories~\cite{liang2025wonderland,bai2025recammaster}, including dynamic scenes~\cite{fan2025omniview}, and differ in how they assign time positions to views: FrameCrafter and VGGT-Diff remove them for unordered views~\cite{wu2026framecrafter,chen2026vggtdiff}, RoGe only for reference views~\cite{lang2026roge}, and iMontage gives each image its own~\cite{fu2025imontage}.
Prior probes measure 3D awareness in pretrained visual models~\cite{elbanani2024probing} and locate camera information across transformer layers and noise levels~\cite{bahmani2024ac3d}; we find that frozen denoising carries reference detail only in single-frame slots.

\paragraph{Camera control in video generation models.}
Early methods steer coarse camera motion with motion LoRAs~\cite{guo2023animatediff,sun2024dimensionx} or training-free interventions~\cite{hou2024training}.
Later methods give each frame's extrinsics~\cite{wang2023motionctrl} or Pl\"ucker ray maps~\cite{he2024cameractrl,xu2024camco} to ControlNet-like~\cite{zhang2023adding} branches~\cite{bahmani2024vd3d} or transformer blocks~\cite{bai2025recammaster}, and epipolar or cross-view attention keeps generated views consistent~\cite{xu2024camco,kuang2024collaborative,bai2025syncammaster}; others regenerate a source video along a new camera path~\cite{vanhoorick2024generative,zhang2025recapture,bai2025recammaster,yu2025trajectorycrafter}.
Relative encodings such as PRoPE and UCPE place camera geometry in attention~\cite{kong2024eschernet,miyato2023gta,li2025cameras,zhang2025unified}, either inside the pretrained attention~\cite{huang2026solarwm} or in a parallel branch~\cite{zhang2025unified,jin2026crepe}, sometimes only in selected layers to limit the effect on pretrained features~\cite{bahmani2024ac3d,jin2026crepe}.
We retain UCPE's parallel branch to study the time position of each camera with its encoding fixed.

\paragraph{Frame-level control under temporal compression.}
Temporal compression maps several frames with different camera poses to one latent~\cite{yu2024language,yang2024cogvideox,kong2024hunyuanvideo,wan2025wan,hacohen2024ltxvideo}.
Existing methods sample poses at the latent rate~\cite{he2025cameractrl} or merge per-frame Pl\"ucker rays into each latent~\cite{bahmani2024ac3d,lang2026roge}, SANA-WM adds a Pl\"ucker branch at the original frame rate to latent-rate UCPE~\cite{zhu2026sanawm}, and other frame-level conditions are grouped by latent~\cite{yu2025gamefactory} or given their own time positions, which may be fractional~\cite{nvidia2026cosmos,cai2025videocanvas,guo2026shotplan,bai2026pefield}.
Turning one camera at a time, we find that each frame follows its own camera only with camera registers at its time position and joint frame-pose perturbations, both introduced in \cref{sec:perframe}.

%% file: sec/3_method.tex
\section{Method}
\label{sec:method}
\label{sec:prelim}
\label{sec:camera}

\nextview (\cref{fig:method}) generates sparse novel views and videos along camera trajectories from one or a few posed images.
To preserve what the frozen backbone does well and train only what it lacks, we build sparse-view synthesis on native priors (\cref{sec:formulation}), add per-frame camera control for trajectories (\cref{sec:perframe}), and train one model for both (\cref{sec:training}).

\paragraph{Task and base model.}
Given $M$ reference images with known cameras and $N$ target cameras, we synthesize the corresponding views of a static scene.
Each camera comprises intrinsics $K$ and world-to-camera extrinsics $[R\mid t]$.
We build on MiniMax-H3 (H3)~\cite{minimax2026h3}, a flow-matching diffusion transformer~\cite{peebles2022scalable} with 3D rotary position embeddings (RoPE)~\cite{su2021roformer} that takes no camera input.
We write $\sigma\in[0,1]$ for its noise level, with $\sigma{=}1$ pure noise.
Its variational autoencoder (VAE) produces single-frame and temporally compressed four-frame latents.
Every 17 frames become latents of 1, 4, 4, 4, and 4 frames, so latent slots $0, 5, 10, \ldots$ hold single-frame latents, which we call \emph{single-frame slots}.

\subsection{Sparse-View Synthesis with Native Priors}
\label{sec:formulation}

\paragraph{Probing the frozen backbone.}
Before any NVS training, we test whether the frozen H3 can already perform a noisy form of cross-view completion~\cite{weinzaepfel2022croco}, which restores a corrupted view from a clean view of the same scene.
Let $z^{r}$ be the latent of a clean reference view and $z^{1}_0,\ldots,z^{N}_0$ the latents of $N$ target views of one scene.
We noise the targets to $z^{n}_{\sigma}=(1-\sigma)z^{n}_0+\sigma\epsilon^{n}$ with $\epsilon^{n}\sim\mathcal{N}(0,I)$ and denoise them with the frozen model.
Following SDEdit~\cite{meng2022sdedit}, the sampler starts at $\sigma$ instead of pure noise:
\begin{equation}
  \hat z^{1:N}_0=\Phi_{\sigma}\big(z^{1:N}_{\sigma}\mid z^{r},\pi\big),
  \label{eq:probe}
\end{equation}
where $\Phi_{\sigma}$ is this sampler with the scene caption as text, $\hat z^{n}_0$ are the restored targets, $\pi$ assigns each view its time position, and $z^{r}{=}\varnothing$ omits the reference view.

\input{fig/probes}

\vspace{-2mm}
\paragraph{Probing temporal placement.}
Views of a static scene have no temporal order, so we compare three placements $\pi$ on the video timeline (\cref{fig:probes}).
We use 24 object-centric uCO3D scenes~\cite{liu2025uncommon} with $N{=}3$ targets $30^\circ$ to $120^\circ$ from the reference and $\sigma{=}0.9$.
\emph{Shared time 0} puts all views at time position $0$, as in set-based formulations~\cite{wu2026framecrafter,chen2026vggtdiff}.
\emph{Consecutive slots} use latent slots $0$--$3$ like adjacent video frames, where slots $1$--$3$ hold four-frame latents during pretraining.
\emph{Single-frame slots} use latent slots $0, 5, 10, 15$.
Relative to denoising without the reference, consecutive slots gain little and shared time 0 is worse, as its views share every RoPE coordinate.
Only single-frame slots let targets take on reference content.

\input{fig/noise_probe}
\input{fig/method}

\vspace{-2mm}
\paragraph{Probing the noise level.}
The noise level determines how much of the input survives denoising~\cite{meng2022sdedit}, and thus how much viewpoint information must come from a camera.
AC3D finds camera motion set early in denoising~\cite{bahmani2024ac3d}, and we locate where the frozen backbone loses the viewpoint.
On 64 uCO3D scenes with targets $15^\circ$ to $120^\circ$ from the reference, we apply \cref{eq:probe} on single-frame slots to one target at a time and measure its rotation error from the real view with VGGT-$\Omega$~\cite{wang2026vggtomega} (\cref{fig:noise}).
With a same-scene reference, the median error at $\sigma{=}0.85$ is $2.5^\circ$, against $17.6^\circ$ when an unrelated view replaces $z^{r}$ under the same caption.
H3 thus restores noisy targets from the reference and keeps their viewpoints without camera input.
The error rises steeply above $\sigma{=}0.9$, where the noisy target no longer shows the viewpoint.

\vspace{-2mm}
\paragraph{Model design.}
\label{sec:model}
Following these findings, every reference and sparse target view occupies its own single-frame slot (\cref{fig:method}).
Reference $m$ takes slot $5(m{-}1)$ and target $n$ takes slot $5(M{+}n{-}1)$, and the VAE encodes each view separately.
The transformer processes the text tokens and the tokens of all views jointly, with the reference tokens modulated at zero noise as in Diffusion Forcing~\cite{chen2024diffusion} and all target tokens at one shared noise level $\sigma$.
To preserve the backbone, we freeze it and train only LoRA updates~\cite{hu2021lora} and a camera branch.

\vspace{-2mm}
\paragraph{Camera branch.}
The camera branch supplies the missing viewpoint as a relative positional encoding in attention.
Cameras are expressed relative to the first reference, with translations normalized by the references' scene depth (\cf ZeroNVS~\cite{sargent2023zeronvs}).
Let token $i$ have patch center $\tilde u_i$ in homogeneous pixel coordinates and belong to a view with camera $(K,[R\mid t])$.
Its viewing ray leaves the camera center $-R^\top t$ in direction $d_i\propto R^\top K^{-1}\tilde u_i$.
Following UCPE~\cite{zhang2025unified}, we represent this ray by the world-to-ray transform $T_i\in\mathrm{SE}(3)$ with origin at the camera center and $z$ axis along $d_i$, so intrinsics and extrinsics form one per-token quantity.

To relate tokens through their relative transforms, we follow GTA and PRoPE~\cite{miyato2023gta,li2025cameras} and use a camera attention $\mathcal{C}$ with eight heads.
Half of each head's channels use 2D RoPE on image coordinates. On the other half, the query $q_i$ and key $k_j$ give the logit $\ell_{ij}$ and the values $w_j$ the output $o_i$:
\begin{equation}
  \ell_{ij}=q_i^\top\mathbf{T}_i\mathbf{T}_j^{-1}k_j,\qquad
  o_i=\mathbf{T}_i\textstyle\sum_j \alpha_{ij}\,\mathbf{T}_j^{-1}w_j,
  \label{eq:ray}
\end{equation}
where $\mathbf{T}_i=I\otimes T_i$ applies $T_i$ to every four-channel block of features, and $\alpha_{ij}$ are softmax weights over the summed logits of both halves.
Text tokens do not enter the branch, and we omit UCPE's absolute-orientation input so the conditioning depends only on relative camera geometry.
To limit its effect on pretrained features, the branch runs parallel to the self-attention in every transformer block:
\begin{equation}
  x \leftarrow x + g_{\mathrm{attn}} \odot \big[\operatorname{Attn}(\hat h)
  + W_o\,\mathcal{C}(\hat h;\{T_i\})\big],
  \label{eq:branch}
\end{equation}
where $x$ denotes the token features, $\hat h$ the block's modulated input, $\operatorname{Attn}$ its pretrained self-attention, $g_{\mathrm{attn}}$ its gate, and $W_o$ a zero-initialized output projection.
The transforms $T_i$ thus enter only the branch and not the LoRA-adapted self-attention, and the branch adds nothing at initialization.

\vspace{-2mm}
\paragraph{Training objective.}
With clean target latents $z_0$ noised to $z_\sigma$ as in the probe, we train with H3's flow-matching objective~\cite{lipman2022flow,liu2022flow} on the targets only:
\begin{equation}
  \mathcal{L}=
  \mathbb{E}_{z_0,\epsilon,\sigma}
  \big\|v_\theta(z_\sigma,\sigma,y)-(\epsilon-z_0)\big\|^2,
  \label{eq:flow}
\end{equation}
where $v_\theta$ is the velocity the model predicts for the targets, $\theta$ its trainable parameters, and $y$ the text and the clean references with all cameras.
To concentrate training where the camera is needed, we sample $\xi\sim\mathcal{U}(0,1)$ and set $\sigma=s\xi/(1+(s-1)\xi)$~\cite{esser2024scaling}, where $s>1$ shifts samples toward high noise.
The viewpoint survives stronger noise at higher resolution, so we use $s{=}5$ at $256^2$ and $s{=}12$ at $768^2$.

\subsection{Trajectory Control in Compressed Latents}
\label{sec:perframe}

\input{fig/perframe_matrix}

\paragraph{Probing camera control in four-frame latents.}
For long trajectories, we keep H3's native four-frame latents, so one latent holds four frames with four different cameras at a single time position.
The \emph{direct extension} widens the camera attention of \cref{eq:ray} to four groups of eight heads with one group per frame, so that every token of the latent carries the cameras of all four frames.
We train it for 5k steps at $256^2$ with batch size 256.
To test whether each frame follows its own camera, we turn the camera of one frame $a\in\{1,\ldots,4\}$ of a latent by $+3^\circ$ and by $-3^\circ$ about its vertical axis.
With all other inputs and the noise held fixed, we measure which output frames $b$ move.
The response $\rho_{ab}$ measures how far frame $b$ moves relative to an exact turn of its own camera, so ideally the turned frame $a$ has $\rho_{aa}{=}1$ and every other frame $b$ has zero cross-talk $\rho_{ab}$.
Each move is the median horizontal optical flow (dense inverse search~\cite{kroeger2016fast}) of frame $b$ from the unperturbed generation to the $+3^\circ$ one minus that to the $-3^\circ$ one.
The exact move is the same quantity for the unperturbed frame $b$ warped with the homographies of $\pm3^\circ$ turns of its camera, which are exact for a pure rotation.

\vspace{-2mm}
\paragraph{Locating the per-frame failure.}
We first test the autoencoder, warping one frame of a real clip to a camera turned by $\pm3^\circ$ before encoding and decoding it.
It passes (\cref{fig:perframe-matrix}, bottom left): on five DL3DV clips~\cite{ling2023dl3dv10k}, the turned frame keeps its turn ($\rho_{aa}{=}.98$--$1.02$) and the other frames stay in place.
The direct extension fails (bottom right): on ten DL3DV scenes, the first frame ignores its camera ($\rho_{11}{=}.00$) and only the last mostly follows its own ($\rho_{44}{=}.81$).
Turning frame 2 or 3 moves frames 1--3 together (.10--.42).

\input{tab/perframe_main}

\vspace{-2mm}
\paragraph{Per-frame control in existing models.}
Most public models with cameras in compressed latents share this failure (\cref{tab:perframe-main}).
SANA-WM~\cite{zhu2026sanawm} responds partly and only at the last frame of each latent, and Cosmos~3~\cite{nvidia2026cosmos} ignores single-frame turns.
Uni3C~\cite{cao2025uni3c} follows them only in part, and VGGT-Diff~\cite{chen2026vggtdiff} ignores them at the first frame.
Two models follow every frame: RoGe~\cite{lang2026roge} conditions on per-frame geometry, and SEVA~\cite{zhou2025stable} has no temporal compression.
The cameras thus reach a four-frame latent but cannot address its frames, a failure with two causes.
First, each frame's camera must reach tokens of that frame, but a four-frame latent has none: all of its tokens encode the four frames jointly and share one time position.
Second, on smooth trajectories a frame's viewpoint rarely departs from what its latent's other frames imply, so the model can ignore each frame's camera.

\vspace{-2mm}
\paragraph{Camera registers.}
To remove the first cause, \emph{camera registers}~\cite{darcet2023vision} give each frame tokens at its own time position.
For frame $f\in\{1,\ldots,4\}$ of a four-frame latent, we initialize a $2{\times}2$ grid of tokens $r_{f,c}$ from the mean patch embedding in each cell $c$ and place each at the 3D RoPE position:
\begin{equation}
  p(r_{f,c})=(\tau+(f{-}1)\,\Delta\tau,\ \mu_c),
  \label{eq:register}
\end{equation}
where $\tau$ is the time position of the latent's first frame, $\Delta\tau$ the spacing of consecutive frames on H3's timeline, and $\mu_c$ the center of cell $c$ (\cref{fig:method}).
This placement follows the temporal alignment of content and action conditions~\cite{cai2025videocanvas,nvidia2026cosmos}.
Registers enter the camera branch (\cref{eq:branch}) with their frame's viewing ray through the cell center and share the target noise level.
The compressed tokens carry no camera and read each frame's camera from its registers through self-attention, and the registers themselves are discarded before decoding.

\vspace{-2mm}
\paragraph{Joint frame-pose perturbations.}
To remove the second cause, we change one frame of a latent and its camera during training, so the other three frames no longer imply its viewpoint and the model must read its camera.
To keep both the new frame and its camera real, \emph{far substitution} draws them from the same video.
In each four-frame latent, it replaces one randomly chosen frame with probability 0.5 by a frame 4 to 12 frames away.
We use it at both resolutions (\cref{sec:exp-factorial}).

\subsection{Unifying Sparse-View and Trajectory Synthesis}
\label{sec:training}

\paragraph{Unified training.}
Single-frame slots and four-frame latents are native to the backbone, and in each the camera enters only tokens of a single frame (single-frame views and registers).
One camera branch and one set of weights therefore serve both tasks.
Training alternates sparse-view and trajectory steps under \cref{eq:flow}, with the noise shift in both.

\vspace{-2mm}
\paragraph{Inference modes.}
\emph{Image mode} generates every requested view as a single-frame view, and \emph{video mode} follows SEVA's two-pass procedure~\cite{zhou2025stable} for long trajectories.
Video mode first generates sparse anchor views along the path as single-frame views and then the intervals between consecutive anchors in parallel as clips.
Each clip takes its two bounding anchors and the two nearest input views as references.
Four-frame latents suit small inter-frame motion, and our training clips use frame strides of one to five.
When requested cameras lie farther apart, we insert interpolated cameras until a plane at the scene depth moves by at most 7\,px per frame (at $576^2$) and keep only the requested frames.

%% file: fig/probes.tex
\begin{figure}[t]
\centering
\includegraphics[width=\linewidth]{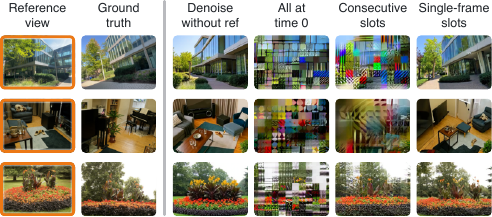}
\vspace{-4mm}
\caption{\textbf{Temporal placement in frozen H3} (no camera input) on DL3DV and Mip-NeRF 360 scenes.
Targets noised to $\sigma{=}0.9$ are denoised alone or with a clean reference placed as labeled.
Shared time~0 yields mosaics and consecutive slots corrupt targets.
Mean LPIPS over 24 uCO3D scenes, left to right: .548, .690, .533, .450.}
\label{fig:probes}
\end{figure}

%% file: fig/noise_probe.tex
\begin{figure}[t]
\centering
\includegraphics[width=\linewidth]{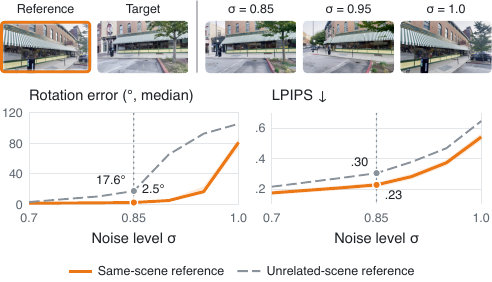}
\vspace{-4mm}
\caption{\textbf{Noise-level probe on frozen H3.} A real target is noised to $\sigma$ and denoised next to a reference on single-frame slots, without camera input. Top: a DL3DV example. Bottom: median rotation error and mean LPIPS over 64 uCO3D scenes (5 targets each).
}
\label{fig:noise}
\end{figure}

%% file: fig/method.tex
\begin{figure*}[t]
\centering
\includegraphics[width=\textwidth]{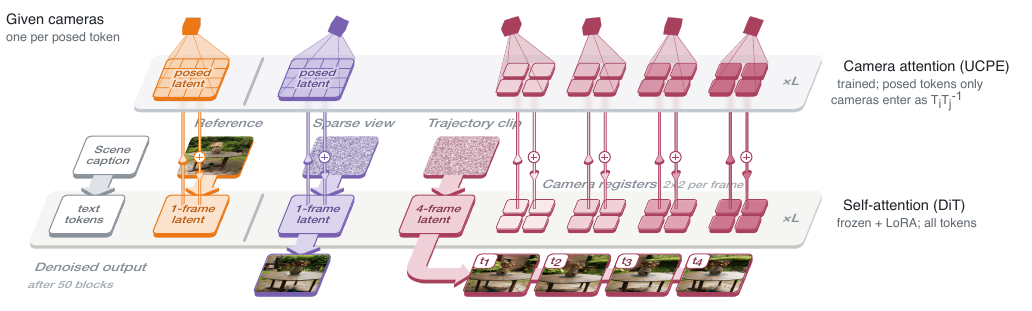}
\vspace{-4mm}
\caption{\textbf{Method overview.} References and sparse target views occupy single-frame latents, and each four-frame trajectory latent receives four $2{\times}2$ register grids, one per frame (\cref{eq:register}), which are discarded before decoding. Per-token ray transforms $T_i$ enter only the camera attention, which runs parallel to the frozen, LoRA-adapted self-attention in all $L{=}50$ blocks and processes only tokens that carry a camera.}
\label{fig:method}
\end{figure*}

%% file: fig/perframe_matrix.tex
\begin{figure}[t]
\centering
\includegraphics[width=\linewidth]{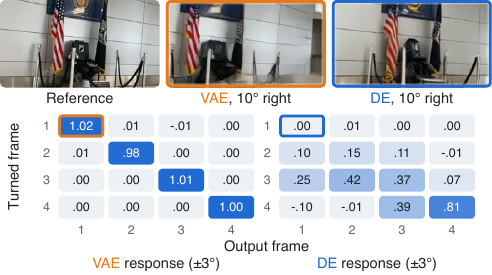}
\vspace{-4mm}
\caption{\textbf{Locating the per-frame failure.} Top: frame 1 of a real clip (left), turned $10^\circ$ by warping it before H3's autoencoder (VAE) or by turning its camera in the direct extension (DE). Only the VAE output turns. Bottom: response $\rho_{ab}$ to $\pm3^\circ$ turns, where outlined cells match the top images and a clean diagonal is ideal.
}
\label{fig:perframe-matrix}
\end{figure}

%% file: tab/perframe_main.tex
\begin{table}[t]
\centering
\caption{\textbf{Per-frame camera control in existing models.} Response $\rho_{aa}$ to a $\pm3^\circ$ turn of a latent's first, middle (Mid), or last frame, or of all its frames (All). X-talk: mean $|\rho_{ab}|$ over $b\neq a$. ($n\times$): frames per latent. --: not measured. Scenes by block: DL3DV, SANA-WM demos, SEVA's 10 DL3DV scenes used by RoGe.
}
\label{tab:perframe-main}
\vspace{-2mm}
\footnotesize
\setlength{\tabcolsep}{3.4pt}
\begin{tabular}{@{}lccccc@{}}
\toprule
Model & First & Mid & Last & All & X-talk$\downarrow$ \\
\midrule
H3 autoencoder (4$\times$) & 1.02 & 1.00 & 1.00 & -- & .00 \\
Direct extension, $256^2$ (4$\times$) & .00 & .26 & .81 & .80 & .13 \\
\midrule
SEVA~\cite{zhou2025stable} (1$\times$) & .96 & .95 & .96 & .94 & .00 \\
SANA-WM~\cite{zhu2026sanawm} (8$\times$) & .00 & .00 & .39 & .28 & .03 \\
Cosmos 3~\cite{nvidia2026cosmos} (4$\times$) & .03 & .04 & .03 & .29 & .02 \\
Uni3C~\cite{cao2025uni3c} (4$\times$) & .03 & .42 & .19 & .45 & .01 \\
\midrule
RoGe~\cite{lang2026roge} (4$\times$) & .96 & .97 & .97 & .96 & .00 \\
VGGT-Diff~\cite{chen2026vggtdiff} (4$\times$) & $-$.01 & .80 & .92 & .81 & .09 \\
\bottomrule
\end{tabular}
\end{table}

%% file: sec/4_experiments.tex
\section{Experiments}
\label{sec:exp}

\subsection{Experimental Setup}
\label{sec:exp-setup}

\paragraph{Training.}
Sparse-view samples come from DL3DV-10K~\cite{ling2023dl3dv10k}, RealEstate10K~\cite{zhou2018stereo}, MVImgNet~\cite{yu2023mvimgnet}, uCO3D~\cite{liu2025uncommon}, ScanNet++~\cite{yeshwanth2023scannet}, CA-1M~\cite{lazarow2024cubify}, and static SpatialVID~\cite{wang2025spatialvid} scenes, and trajectory clips come from all of them except MVImgNet and ScanNet++, with evaluation scenes excluded.
Each sparse-view sample has 8 views (21 at $768^2$) with 1 to~7 references, and each trajectory sample is a 22-frame clip (56 at $768^2$) with 1 to~4 references.
Our model trains for 15k steps at $256^2$ with batch size 256, then 2k steps at $768^2$ with batch size 64, and takes Gemma~4~\cite{gemmateam2026gemma4} captions of the references as text.
Training takes about 650 H100-equivalent GPU-hours (by peak BF16 throughput), less than the 2,560 H100 GPU-hours of Uni3C~\cite{cao2025uni3c}, which also builds on a pretrained video model.

\paragraph{Benchmarks and baselines.}
For sparse views, we use the Mip-NeRF 360~\cite{barron2021mipnerf} and DL3DV-140~\cite{ling2023dl3dv10k} splits of SEVA's benchmark~\cite{zhou2025stable} under the protocol of FrameCrafter~\cite{wu2026framecrafter}, with one, three, or six inputs and one target view per call.
For trajectories, we use SEVA's trajectory split of DL3DV and Tanks and Temples~\cite{knapitsch2017tanks}, which we call DL3DV-Traj and T\&T-Traj.
Controlled studies use a coverage-balanced benchmark of 121 scenes from eight datasets, with one or three inputs and four targets per scene, ranging from views the inputs cover to views more than $90^\circ$ from them.
We compare with regression-based and diffusion-based methods, which run with official code and weights on the same inputs and cameras and do not see target images, except for published numbers marked with $^\dagger$.
On trajectories, RoGe~\cite{lang2026roge}, VGGT-Diff~\cite{chen2026vggtdiff}, and GEN3C~\cite{ren2025gen3c} receive the same subdivided paths as our video mode, and all methods are scored only on the requested views, not on the inserted ones.

\paragraph{Metrics.}
We measure image quality with PSNR, LPIPS~\cite{zhang2018unreasonable}, and DreamSim (DSim)~\cite{fu2023dreamsim}.
To test whether views follow the requested cameras, we report camera accuracy, the percentage of views whose VGGT-$\Omega$ rotation and translation direction lie within $10^\circ$ and $30^\circ$ of the request.
Epipolar accuracy is the percentage of views whose median epipolar distance to the inputs is below 2\,px.
For trajectories, thresholded symmetric epipolar distance (TSED)~\cite{yu2023long} applies this epipolar test to consecutive generated frames, and absolute pose error (APE)~\cite{lang2026roge} compares VGGT-$\Omega$ cameras with the requested ones after $\mathrm{Sim}(3)$ alignment.
Temporal optical-flow error (tOF)~\cite{chu2020tecogan} measures temporal stability as the RAFT~\cite{teed2020raft} flow difference between consecutive generated and ground-truth frames.

\subsection{Comparison with Existing Methods}
\label{sec:exp-sparse}
\label{sec:exp-traj}

\input{tab/sparse}
\input{fig/qual_sparse}

\paragraph{Results on sparse views.}
Our model achieves the best LPIPS and DreamSim in all six sparse-view settings of \cref{tab:sparse}.
The advantage is largest with a single input, where much of the target view is unobserved, and on Mip-NeRF 360 our DreamSim improves upon the next-best method, SEVA, from .287 to .192.
Among diffusion-based methods, our model also achieves the highest PSNR with three or six inputs, and it outperforms FrameCrafter and VGGT-Diff, which discard temporal positions, on all three metrics in their supported settings.
Regression-based LagerNVS~\cite{szymanowicz2026lagernvs} reaches up to 1.8\,dB higher PSNR with multiple inputs but blurs content that no input observes (\cref{fig:qual-sparse}), and its LPIPS and DreamSim trail ours in every setting, even with six inputs.

\input{tab/traj}

\paragraph{Results on camera trajectories.}
Both inference modes of \cref{sec:training} achieve the best LPIPS, DreamSim, and tOF on DL3DV-Traj and T\&T-Traj (\cref{tab:traj}).
On T\&T-Traj, the video mode lowers tOF from 13.2\,px for the best baseline (AnyRecon) to 7.7\,px, and its rotation error is the lowest ($1.76^\circ$ vs.\ $2.83^\circ$ for VGGT-Diff).
On DL3DV-Traj, SEVA leads in TSED (.988) and rotation error ($2.14^\circ$), and our video mode ties DepthSplat for the lowest translation error.
Against every geometry-conditioned video model in \cref{tab:traj}, including those given the same subdivided paths, our video mode has higher TSED and lower pose errors on both benchmarks.
Our PSNR trails that of LagerNVS (by 1.3 and 2.0\,dB) and several geometry-conditioned video models, all with weaker perceptual metrics.
One model thus serves both settings with the best perceptual quality and follows the requested cameras more closely than geometry-conditioned methods.

\subsection{Ablation Studies}
\label{sec:exp-ablation}

Our ablations test each part of \cref{sec:method} under matched training, and each variant changes one setting of the full recipe.

\input{tab/ablation}

\paragraph{View placement and noise shift.}
\label{sec:exp-native}
Single-frame slots and the noise shift are both needed, most of all for views far from the inputs (\cref{tab:ablation}).
Placing all views at time 0, as in set-based methods~\cite{wu2026framecrafter,chen2026vggtdiff}, yields the worst LPIPS and DreamSim and lowers PSNR by 0.84\,dB, consistent with \cref{fig:probes}.
Removing the noise shift ($s{=}1$) instead reduces epipolar accuracy from 41.4\% to 22.8\%, as the high noise levels that set the viewpoint are sampled less often (\cref{fig:noise}).
Both ablations reduce camera accuracy by 5--6 points overall and more beyond $90^\circ$, from 69\% to 57\% and 44\%.
Consecutive slots, which hold four-frame latents in pretraining, degrade every metric and cost 4 points of camera accuracy beyond $90^\circ$.
These results support placing every view in its own single-frame slot and sampling high noise levels often during training.

\input{tab/perframe_ours}

\paragraph{Camera registers and far substitution.}
\label{sec:exp-perframe}
\label{sec:exp-factorial}
The two components are complementary, and only together do all frames of a latent follow their own cameras (\cref{tab:perframe-ours}).
With registers or far substitution alone, the first three frames respond only partially to their cameras ($\rho_{aa}$ of .69 and .51).
With both, each of them reaches a near-unit response (1.09 on average), and cross-talk falls from .13 for the direct extension to .03.
Over the direct extension, TSED rises from .347 to .601 and tOF falls from 7.56 to 5.91\,px, with little change in PSNR or LPIPS.
Registers alone account for most of the TSED gain (.558), and far substitution alone raises tOF to 8.99\,px.
Registers thus make individual frames addressable, and far substitution makes their cameras consequential.

\input{tab/unified}

\paragraph{Unified vs.\ specialist models.}
\label{sec:exp-unified}
One model trained on both tasks matches or exceeds each specialist (\cref{tab:unified}).
Each specialist trains on one task for 5k steps, and the unified model alternates tasks, so it receives half of each specialist's per-task training after 5k steps (Unified$^{\mathrm{c}}$) and all of it after 10k steps (Unified$^{\mathrm{d}}$).
Despite half the per-task training, Unified$^{\mathrm{c}}$ outperforms the sparse-view specialist, most in camera accuracy (85.5\% vs.\ 82.5\%), and matches the trajectory specialist.
With matched per-task training, Unified$^{\mathrm{d}}$ surpasses both specialists in every metric.
The two tasks thus appear to reinforce each other rather than compete.

%% file: tab/sparse.tex
\begin{table*}[t]
\centering
\caption{\textbf{Sparse-view synthesis} from one, three, or six inputs on the Mip-NeRF 360 and DL3DV-140 splits of SEVA's benchmark~\cite{zhou2025stable} under FrameCrafter's protocol~\cite{wu2026framecrafter}, one target view per call.
FrameCrafter and VGGT-Diff do not support a single input, and YoNoSplat requires at least two (--).
Shading: \colorbox{rankfirst}{first}, \colorbox{ranksecond}{second}, and \colorbox{rankthird}{third} best per column; $^\dagger$published numbers.}
\label{tab:sparse}
\scriptsize
\setlength{\tabcolsep}{1.4pt}
\begin{tabular}{@{}l cccccc c cccccc c cccccc@{}}
\toprule
& \multicolumn{6}{c}{1 input view} & & \multicolumn{6}{c}{3 input views} & & \multicolumn{6}{c}{6 input views} \\
\cmidrule(lr){2-7}\cmidrule(lr){9-14}\cmidrule(lr){16-21}
& \multicolumn{3}{c}{Mip-NeRF 360} & \multicolumn{3}{c}{DL3DV} & & \multicolumn{3}{c}{Mip-NeRF 360} & \multicolumn{3}{c}{DL3DV} & & \multicolumn{3}{c}{Mip-NeRF 360} & \multicolumn{3}{c}{DL3DV} \\
\cmidrule(lr){2-4}\cmidrule(lr){5-7}\cmidrule(lr){9-11}\cmidrule(lr){12-14}\cmidrule(lr){16-18}\cmidrule(lr){19-21}
Method & PSNR$\uparrow$ & LPIPS$\downarrow$ & DSim$\downarrow$ & PSNR$\uparrow$ & LPIPS$\downarrow$ & DSim$\downarrow$ & & PSNR$\uparrow$ & LPIPS$\downarrow$ & DSim$\downarrow$ & PSNR$\uparrow$ & LPIPS$\downarrow$ & DSim$\downarrow$ & & PSNR$\uparrow$ & LPIPS$\downarrow$ & DSim$\downarrow$ & PSNR$\uparrow$ & LPIPS$\downarrow$ & DSim$\downarrow$ \\
\midrule
\multicolumn{21}{@{}l}{\textbf{Regression-based models}} \\
LagerNVS~\cite{szymanowicz2026lagernvs} & \fst{14.07} & .855 & .763 & 12.74 & .716 & .487 &  & \fst{18.15} & .484 & .238 & \fst{18.60} & .420 & .216 &  & \fst{19.57} & .412 & .175 & \fst{20.27} & .332 & .140 \\
LVSM~\cite{jin2024lvsm} & \trd{12.58} & .760 & .684 & 13.01 & .666 & .496 &  & 14.16 & .649 & .585 & 15.77 & .481 & .330 &  & 15.17 & .612 & .592 & 17.27 & .397 & .265 \\
YoNoSplat~\cite{ye2026yonosplat} & -- & -- & -- & -- & -- & -- &  & \trd{15.81} & .599 & .334 & 15.90 & .539 & .326 &  & 16.94 & .521 & .229 & 17.94 & .436 & .220 \\
DA3~\cite{lin2025depth} & 12.19 & .801 & .762 & 12.45 & .766 & .738 &  & 15.55 & .543 & .375 & 16.01 & .446 & .281 &  & 17.28 & .443 & .257 & 18.12 & .337 & .180 \\
\midrule
\multicolumn{21}{@{}l}{\textbf{Diffusion-based models}} \\
SEVA~\cite{zhou2025stable} & 12.30 & \snd{.581} & \snd{.287} & 12.83 & \snd{.513} & \snd{.234} &  & 15.31 & .406 & .162 & 16.15 & \trd{.340} & \trd{.125} &  & 16.54 & \trd{.344} & .121 & 18.31 & .254 & .081 \\
GeoNVS~\cite{kang2026geonvs} & 12.45 & \trd{.596} & \trd{.299} & \fst{13.41} & .537 & \trd{.268} &  & 15.05 & .458 & .179 & 15.84 & .399 & .158 &  & 16.03 & .407 & .138 & 17.60 & .320 & .110 \\
MVGenMaster~\cite{cao2025mvgenmaster} & 12.12 & .635 & .467 & 12.52 & .558 & .316 &  & 15.61 & \trd{.401} & \trd{.144} & 16.18 & .355 & .133 &  & 16.78 & .357 & .115 & 17.81 & .291 & .095 \\
GEN3C~\cite{ren2025gen3c} & \snd{12.99} & .630 & .323 & \snd{13.14} & \trd{.535} & .278 &  & 14.57 & .537 & .220 & 14.82 & .467 & .220 &  & 15.59 & .435 & .156 & 16.80 & .345 & .126 \\
FrameCrafter~\cite{wu2026framecrafter} & -- & -- & -- & -- & -- & -- &  & 14.01 & .474 & .165 & 14.73$^\dagger$ & .351$^\dagger$ & .129$^\dagger$ &  & 15.54 & .362 & \trd{.110} & 17.18$^\dagger$ & \trd{.223}$^\dagger$ & \trd{.066}$^\dagger$ \\
VGGT-Diff~\cite{chen2026vggtdiff} & -- & -- & -- & -- & -- & -- &  & 15.71 & \snd{.365} & \snd{.115} & \trd{16.79} & \snd{.285} & \snd{.094} &  & \trd{17.31} & \snd{.281} & \snd{.079} & \trd{19.28}$^\dagger$ & \snd{.198}$^\dagger$ & \snd{.054}$^\dagger$ \\
\paper & 12.33 & \fst{.523} & \fst{.192} & \trd{13.02} & \fst{.467} & \fst{.173} &  & \snd{16.36} & \fst{.298} & \fst{.087} & \snd{17.10} & \fst{.259} & \fst{.075} &  & \snd{18.17} & \fst{.234} & \fst{.064} & \snd{19.48} & \fst{.178} & \fst{.045} \\
\bottomrule
\end{tabular}
\end{table*}

%% file: fig/qual_sparse.tex
\begin{figure*}[t]
\centering
\includegraphics[width=\textwidth]{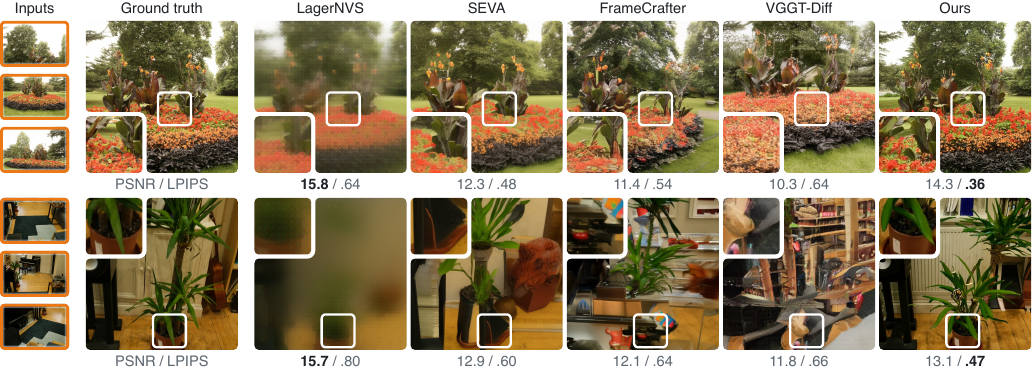}
\caption{\textbf{Sparse-view examples} with three inputs (orange) on two Mip-NeRF 360 targets. LagerNVS reaches higher PSNR but blurs content the inputs do not determine, which ours keeps sharp. Insets magnify the marked region. Numbers: PSNR\,/\,LPIPS, best in bold.}
\label{fig:qual-sparse}
\end{figure*}

%% file: tab/traj.tex
\begin{table*}[t]
\centering
\caption{\textbf{Synthesis along camera trajectories} from three inputs on DL3DV-Traj and T\&T-Traj. Both of our modes first generate sparse single-frame anchors, then the other views as single-frame views (image) or as video clips between anchors (video). APE$_R$/APE$_t$: rotation ($^\circ$)/translation (\% of path) error. tOF in px. Geom.: conditioning on reconstruction renders (R) or features (F).
}
\label{tab:traj}
\vspace{-2mm}
\footnotesize
\setlength{\tabcolsep}{2.2pt}
\begin{tabular*}{\textwidth}{@{\extracolsep{\fill}}l c ccccccc c ccccccc@{}}
\toprule
& & \multicolumn{7}{c}{DL3DV-Traj} & & \multicolumn{7}{c}{T\&T-Traj} \\
\cmidrule(lr){3-9}\cmidrule(lr){11-17}
Method & Geom. & PSNR$\uparrow$ & LPIPS$\downarrow$ & DSim$\downarrow$ & TSED$\uparrow$ & tOF$\downarrow$ & APE$_R\downarrow$ & APE$_t\downarrow$ &  & PSNR$\uparrow$ & LPIPS$\downarrow$ & DSim$\downarrow$ & TSED$\uparrow$ & tOF$\downarrow$ & APE$_R\downarrow$ & APE$_t\downarrow$ \\
\midrule
\multicolumn{17}{@{}l}{\textbf{Regression-based models}} \\
LagerNVS~\cite{szymanowicz2026lagernvs} &  & \fst{17.99} & .454 & .225 & .818 & 4.78 & 3.82 & 1.34 &  & \fst{15.50} & .573 & .358 & .150 & 17.2 & 19.11 & 3.96 \\
LVSM~\cite{jin2024lvsm} &  & 15.79 & .471 & .291 & .669 & 6.89 & 14.66 & 3.64 &  & 11.90 & .638 & .536 & .161 & 49.8 & 20.72 & 7.87 \\
YoNoSplat~\cite{ye2026yonosplat} &  & 15.37 & .567 & .319 & .885 & 6.28 & 10.80 & 1.94 &  & 12.14 & .716 & .565 & .292 & 30.9 & 68.31 & 6.79 \\
DA3~\cite{lin2025depth} &  & 15.96 & .468 & .261 & .954 & 3.17 & 2.98 & \trd{0.79} &  & 12.75 & .631 & .453 & .459 & 20.1 & 5.10 & 1.16 \\
DepthSplat~\cite{xu2024depthsplat} &  & 15.86 & .412 & .217 & \snd{.986} & \trd{2.61} & \trd{2.73} & \fst{0.72} &  & 12.47 & .558 & .315 & \fst{.749} & 17.9 & 27.11 & 3.30 \\
\midrule
\multicolumn{17}{@{}l}{\textbf{Multi-view diffusion models}} \\
SEVA~\cite{zhou2025stable} &  & 15.41 & .346 & .137 & \fst{.988} & 2.62 & \fst{2.14} & \trd{0.79} &  & 11.70 & .528 & .270 & \trd{.670} & 14.1 & 3.62 & 1.23 \\
\midrule
\multicolumn{17}{@{}l}{\textbf{Video diffusion models}} \\
ViewCrafter~\cite{yu2024viewcrafter} & R & 12.68 & .539 & .326 & .551 & 6.16 & 23.81 & 3.71 &  & 10.03 & .620 & .445 & .023 & 52.7 & 36.40 & 8.19 \\
GEN3C~\cite{ren2025gen3c} & R & 13.72 & .458 & .206 & .864 & 4.63 & 17.53 & 3.03 &  & 11.80 & .586 & .313 & .402 & 20.2 & 12.66 & 3.09 \\
AnyRecon~\cite{chen2026anyrecon} & R & 16.43 & .316 & .119 & .926 & 2.95 & 6.27 & 1.18 &  & \snd{14.52} & .424 & .157 & .399 & \trd{13.2} & 4.03 & 1.11 \\
FixAnything~\cite{vuong2026fixanything} & R & 13.56 & .540 & .318 & .698 & 6.68 & 11.03 & 3.17 &  & 11.15 & .661 & .482 & .027 & 39.3 & 57.06 & 7.77 \\
VGGT-Diff~\cite{chen2026vggtdiff} & F & \trd{16.89} & \trd{.275} & \trd{.081} & .873 & 3.30 & 5.30 & 1.25 &  & 13.87 & .424 & \trd{.137} & .339 & 15.2 & \trd{2.83} & \trd{1.06} \\
RoGe~\cite{lang2026roge} & F & \snd{17.94} & .281 & .087 & .918 & 2.66 & 6.36 & 1.35 &  & \trd{14.39} & \trd{.411} & .152 & .364 & 17.8 & 2.91 & 1.30 \\
\paper (image) &  & 16.69 & \snd{.258} & \snd{.079} & \trd{.969} & \fst{2.40} & \snd{2.57} & 0.81 &  & 13.39 & \snd{.392} & \snd{.134} & \snd{.696} & \snd{9.4} & \snd{2.29} & \snd{0.56} \\
\paper (video) &  & 16.66 & \fst{.256} & \fst{.078} & .949 & \snd{2.55} & 2.79 & \fst{0.72} &  & 13.54 & \fst{.385} & \fst{.129} & .636 & \fst{7.7} & \fst{1.76} & \fst{0.54} \\
\bottomrule
\end{tabular*}
\vspace{-4mm}
\end{table*}

%% file: tab/ablation.tex
\begin{table}[t]
\centering
\caption{\textbf{View placement and noise shift} on the coverage-balanced benchmark (1 and 3 inputs pooled). Each variant changes one setting, and all train for 15k steps at $256^2$ with batch size 32, then 500 at $768^2$ with batch size 8. Cam./Epi.: camera/epipolar accuracy (\%). Cam.$_{>90^\circ}$: targets more than $90^\circ$ from the nearest input.}
\label{tab:ablation}
\footnotesize
\vspace{-2mm}
\setlength{\tabcolsep}{2.3pt}
\begin{tabular}{@{}l cccccc@{}}
\toprule
Variant & PSNR$\uparrow$ & LPIPS$\downarrow$ & DSim$\downarrow$ & Cam.$\uparrow$ & Epi.$\uparrow$ & Cam.$_{>90^\circ}\!\uparrow$ \\
\midrule
Full recipe                      & \textbf{15.42} & \textbf{.383} & \textbf{.129} & \textbf{91.8} & \textbf{41.4} & \textbf{69.1} \\
Consecutive slots                & 15.32 & .388 & .130 & 89.6 & 38.9 & 65.1 \\
Shared time 0                    & 14.58 & .426 & .160 & 86.6 & 36.1 & 57.1 \\
No shift ($s{=}1$)               & 14.85 & .413 & .136 & 85.6 & 22.8 & 44.3 \\
\bottomrule
\end{tabular}
\end{table}

%% file: tab/perframe_ours.tex
\begin{table}[t]
\centering
\caption{\textbf{Camera registers and far substitution.} All variants train for 5k steps at $256^2$ with batch size 256, the bottom row being the direct extension. Probe: the $\pm3^\circ$ turn test of \cref{sec:perframe}, $\rho_{aa}$ averaged over the first three frames. Reg.: registers. Sub.: far substitution.
}
\label{tab:perframe-ours}

\footnotesize
\setlength{\tabcolsep}{3.6pt}
\begin{tabular}{@{}cccccccc@{}}
\toprule
& & \multicolumn{2}{c}{Probe} & \multicolumn{4}{c}{DL3DV-Traj} \\
\cmidrule(lr){3-4}\cmidrule(l){5-8}
Reg. & Sub. & $\rho_{aa}$ & X-talk$\downarrow$ & PSNR$\uparrow$ & LPIPS$\downarrow$ & TSED$\uparrow$ & tOF$\downarrow$ \\
\midrule
\checkmark & \checkmark & \textbf{1.09} & \textbf{.03} & 14.87 & .457 & \textbf{.601} & \textbf{5.91} \\
\checkmark & $\times$   & .69 & .05 & 14.79 & .461 & .558 & 6.21 \\
$\times$   & \checkmark & .51 & .06 & \textbf{14.93} & \textbf{.455} & .364 & 8.99 \\
$\times$   & $\times$   & .17 & .13 & 14.89 & .460 & .347 & 7.56 \\
\bottomrule
\end{tabular}
\end{table}

%% file: tab/unified.tex
\begin{table}[t]
\centering
\caption{\textbf{Unified vs.\ specialists}, all trained at $256^2$ with batch size 256. Steps: sparse-view\,/\,trajectory. Unified$^{\mathrm{c}}$: one specialist's total steps (matched compute). Unified$^{\mathrm{d}}$: each specialist's per-task steps (matched data). Cam.: camera accuracy (\%).}

\label{tab:unified}
\vspace{-2mm}
\footnotesize
\setlength{\tabcolsep}{2.0pt}
\begin{tabular}{@{}lc ccc ccc@{}}
\toprule
& & \multicolumn{3}{c}{Coverage-balanced} & \multicolumn{3}{c}{DL3DV-Traj} \\
\cmidrule(lr){3-5}\cmidrule(l){6-8}
Model & Steps & PSNR$\uparrow$ & LPIPS$\downarrow$ & Cam.$\uparrow$ & PSNR$\uparrow$ & TSED$\uparrow$ & tOF$\downarrow$ \\
\midrule
Sparse only               & 5k\,/\,--   & 15.23 & .468 & 82.5 & -- & -- & -- \\
Traj.\ only               & --\,/\,5k   & -- & -- & -- & 14.67 & .625 & 6.08 \\
Unified$^{\mathrm{c}}$    & 2.5k\,/\,2.5k & 15.34 & .460 & 85.5 & 14.87 & .601 & 5.91 \\
Unified$^{\mathrm{d}}$    & 5k\,/\,5k   & \textbf{15.58} & \textbf{.453} & \textbf{86.3} & \textbf{15.27} & \textbf{.684} & \textbf{5.49} \\
\bottomrule
\end{tabular}
\end{table}

%% file: sec/5_conclusion.tex
\section{Conclusion}
\label{sec:conclusion}
We present \nextview, a single video diffusion model that synthesizes sparse novel views and continuous trajectories from one or a few posed images.
It achieves the best perceptual quality on all benchmarks and follows the requested cameras on trajectories more closely than geometry-conditioned video models.
It needs no 3D reconstruction, keeping the frozen backbone's latent layouts and adding camera conditioning that reaches each frame.
This light adaptation can bring camera control to stronger open video models.

Our study covers one backbone and one temporal compression factor, and most ablations use a single training run.
Large inter-frame camera motions require interpolated cameras in video mode, and trajectory PSNR trails the regression-based LagerNVS and several geometry-conditioned video baselines.
Applying the same designs to other video backbones and compression factors is a natural next step.

%% file: sec/6_acknowledgments.tex
\section*{Acknowledgments}
This work was supported by the AMD University Program (AUP), which provided AMD Instinct MI300X GPUs through the AMD Developer Cloud.